\documentclass{article}

\usepackage[preprint]{neurips_2026}

\usepackage[utf8]{inputenc} 
\usepackage[T1]{fontenc}    
\usepackage{hyperref}       
\usepackage{url}            
\usepackage{booktabs}       
\usepackage{amsfonts}       
\usepackage{nicefrac}       
\usepackage{microtype}      
\usepackage{xcolor}         
\usepackage{graphicx}       
\usepackage{amsmath}        
\usepackage{subcaption}     
\usepackage{float}
\makeatletter
\renewcommand{\@notice}{}
\makeatother
\title{Contrastive Robustness for Genome Language Models}

\author{Cheng-You Ho \And Hriday Meka}

\begin{document}

\maketitle
\raggedbottom

\begin{abstract}
Genome language models (gLMs) like DNABERT-2 offer promising applications such as identifying whether a DNA sequence encodes an antibiotic-resistance protein. However, these models should be robust to nucleotide-level edits that leave the protein unchanged before they are safe for practical use. We use properties of the genetic code to construct synonymous, missense, nonsense, frameshift, and random variants of each gene. Fine-tuned DNABERT-2 reaches 97\% accuracy on antibiotic-resistance gene classification. For both DNABERT-2 and Nucleotide Transformer v2, we find no statistically clear difference in flip rates between synonymous and missense edits of the same size. We contrastively fine-tune DNABERT-2 with synonymous positives and missense negatives and show that this roughly halves the synonymous flip rate. However, a DeepFool-inspired targeted search remains effective even after contrastive fine-tuning, and the edits it finds transfer to other models only weakly. Through ablation, we find that missense negatives substantially increase the gap between missense and synonymous flip rates. We also analyze sensitivity to nucleotide position within a codon and find that integrated gradients do not provide a useful explanation at that resolution. Our study builds on prior work on gLM robustness and shows both strengths and weaknesses of existing trustworthy-ML methods for gLMs.

\end{abstract}

\begin{figure}[H]
  \centering
  \includegraphics[width=\linewidth]{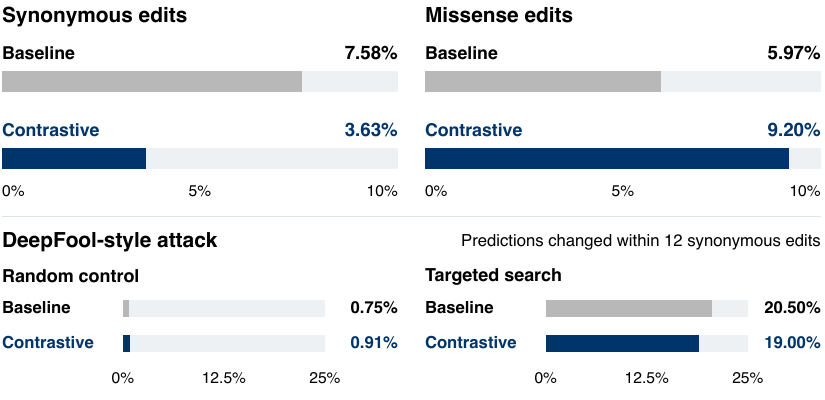}
  \caption{\textbf{Contrastive fine-tuning more than halved the synonymous flip rate.}
  We use fine-tuned DNABERT-2 as our baseline, and Contrastive is DNABERT-2 fine-tuned with both the classification loss and the InfoNCE objective, using random synonymous positives and missense negatives (Random Positive).
  \textbf{Top} At an edit rate of $p=0.3$, the fraction of variants that changed the prediction fell from 7.58\% to 3.63\% for synonymous edits and rose from 5.97\% to 9.20\% for missense edits.
  \textbf{Bottom} Among 1,863 test genes, 12 random synonymous edits changed fewer than 1\% of predictions for either model. The DeepFool-style search in Section~\ref{sec:approach} changed 20.50\% and 19.00\% within 12 edits. This difference is not significant at the $\alpha=0.05$ level. (Tables~\ref{tab:contrastive-arms} and~\ref{tab:targeted-attacks}).}
  \label{fig:main-result}
\end{figure}

\clearpage
\section{Problem Definition}
\label{sec:problem}

DNA is a string of nucleotides \textit{A}, \textit{C}, \textit{T}, and \textit{G}. Nucleotide triplets are called \textit{codons}, most of which correspond to an amino acid, the fundamental element of proteins. There are 64 different codons; however, they only make 20 distinct types of amino acids. Because some codons make the same amino acid, it may be harmless to modify a nucleotide in a DNA sequence if the final protein turns out to be identical.

Genome Language Models (gLMs) such as DNABERT-2 (\citep{zhou2024dnabert2}) are transformers pretrained on DNA sequences. They can be fine-tuned for downstream tasks, such as classifying what DNA sequences lead to antibiotic-resistant proteins, and which do not.

Our goal for this project is to identify whether existing gLMs are robust to input nucleotide modifications in the task of classifying antibiotic-resistance genes. DNABERT-2 and the Nucleotide Transformer (\citep{dalla2025nucleotide}) are our baselines. Because we know which codons have synonyms and which do not, we could cheaply create a variety of input sequences.

\section{Relevance to Trustworthy Aspects}
\label{sec:trustworthy}

We designed metrics, including synonymous flip rate (SFR), missense flip rate (MFR), and $\Delta_{MS}:=\text{MFR}-\text{SFR}$ to quantify gLM robustness. We used the gLM fine-tuned on CARD as our baseline, and employ contrastive fine-tuning to enhance its robustness against synonymous (adversarial) edits. We ran two variants of contrastive fine-tuning by altering how the positive sample is chosen, and our ablation study showed that missense negatives substantially increased the gap between MFR and SFR. We also used the concept of DeepFool to craft adversarial attacks and found it much more effective than random synonymous edits. In addition, we experiment with other trustworthy methods such as integrated gradients (IG), although results show that IG is not effective at codon-level position explanation.



\section{Related Work}
\label{sec:related}

A summary of 5 prior works is shown in \ref{tab:related}. \citet{yoo2024exploring} supports our motivation for this work. \citet{kurth2026explanations} demonstrated that Genome Language Models (gLMs) can be explained. In particular, \citet{ma2025rccr} took advantage of the symmetry of DNA sequences to enhance gLM robustness. Our work builds upon a similar idea. While \citet{ma2025rccr} studies reverse-complement consistency, we investigate invariance to synonymous nucleotide edits and sensitivity to missense edits.

\begin{table}[H]
  \caption{Summary of related work.}
  \label{tab:related}
  \centering
  \small
  \begin{tabular}{p{0.28\linewidth}p{0.62\linewidth}}
    \toprule
    Work & Summary of approach \\
    \midrule
    \citet{yoo2024exploring} & Applied substitutions to DNA sequences and found that DNA models are highly susceptible to adversarial attacks; showed that adversarial training method is a defense mechanism. \\
    \citet{koilakos2026poisoning} & Adversarial contamination of the training data; showed that less than 1\% of poisoning nevertheless negatively impacts the model. \\
    \citet{kurth2026explanations} & Modified gradient division layers of DNABERT-2 and compared it with explanable CNNs; found that gLMs provide reliable, biology-grounded explanations. \\
    \citet{yoo2025llm} & Showed that large language models can perform similarly to genomic language models on predicting antimicrobial resistance genes. \\
    \citet{ma2025rccr} & Takes advantage of reverse-complement symmetry to test model robustness. The regularization method significantly reduces prediction flips and errors.\\
    \bottomrule
  \end{tabular}
\end{table}

\newpage
\section{Methods}
\label{sec:approach}

\paragraph{Metrics and Variant Generation}

We built several variants of each gene $x$, including:

\begin{itemize}
  \item Synonymous: swap a fraction $p$ of eligible interior codons without changing the final protein
  \item Missense: swap a fraction $p$ of eligible interior codons where every swap changes the corresponding amino acid
  \item Nonsense: rewrite one codon to turn it into a stop codon; this would truncate the final amino acid sequence
  \item Frameshift: remove one nucleotide and shift the nucleotide triplet frames; this usually leads to a completely different protein
  \item Random: substitute randomly selected interior nucleotides, matching the number of nucleotide changes in the corresponding synonymous variant
\end{itemize}

We created these variants and compared the gLM's predictions on the variant with its predictions on the original sequence $x$. For each edit type, we calculated the fraction of the five variants per gene whose predictions differed from the original prediction, then averaged these fractions across genes. Thus, we defined the synonymous flip rate (SFR); lower SFR indicates greater consistency under edits that preserve the amino acid sequence. We also defined the missense flip rate (MFR) for variants that change the encoded amino acids, and the control flip rate (CFR) for random nucleotide substitutions. The destructive flip rate (DFR) measures prediction flips under frameshift or nonsense edits. 

We use $\Delta_{MS} = \text{MFR}-\text{SFR}$ to measure differential sensitivity to synonymous and missense edits. A low SFR indicates consistency under protein-preserving edits, while a positive $\Delta_{MS}$ indicates greater sensitivity to missense edits. Since resistance labels are unavailable for edited sequences, a higher MFR does not necessarily imply greater classification accuracy.

\paragraph{Contrastive Fine-Tuning}

To enhance model robustness, we perform contrastive fine-tuning on the InfoNCE objective~\citep{oord2018cpc}:

\begin{align}
  \mathcal{L}_{\mathrm{con}}
  &= -\frac{1}{B}\sum_{b=1}^{B}
    \log \frac{e^{\,\mathrm{sim}(h_\theta(x_b),\,h_\theta(x_b^+))/\tau}}
    {e^{\,\mathrm{sim}(h_\theta(x_b),\,h_\theta(x_b^+))/\tau}
     + \sum_{x^* \in \mathcal{N}(x_b)}
       e^{\,\mathrm{sim}(h_\theta(x_b),\,h_\theta(x^*))/\tau}},
  \quad \\
  \mathcal{L}&=\mathcal{L}_{\mathrm{cls}}
  +\lambda\,\mathcal{L}_{\mathrm{con}}.
  \label{eq:objective}
\end{align}

where $B$ is the number of original gene sequences in a batch, $h_\theta(\cdot)$ is the pooled gLM embedding, $x_b^+$ is the synonymous (positive) sample, and $\mathcal{N}(x_b)$ is the set of negative samples. 

There are several choices for $\mathcal{N}(x_b)$, and we report the result for two such choices. In \textbf{Missense Contrastive Fine-tuning}, $\mathcal{N}(x_b)$ contains the $B-1$ other original genes $x_{j\neq b}$, the $B-1$ other synonymous variants of the other genes $x_{j\neq b}^+$, and $B$ missense variants $x_j^-$, one for each gene in the batch. However, in \textbf{No-Missense Contrastive Fine-tuning}, $\mathcal{N}(x_b)$ only contains the $B-1$ original genes and their synonymous variants; in other words, the missense variants are excluded.

Furthermore, we experimented with two variants of \textbf{Missense Contrastive Fine-tuning} by choosing the positive sample differently. In the \emph{Random Positive} experiment, we edited $p=0.5$ of eligible codons at random into their synonyms; in the \emph{Targeted Positive} experiment, however, we sampled 32 random synonymous recodings at $p=0.5$ and used as $x^+$ the one whose embedding under the baseline model was farthest from the original.

\paragraph{Targeted Synonymous Attack}

Inspired by DeepFool~\citep{moosavi2016deepfool}, we attack the gLMs under a fixed budget of $N=12$ synonymous codon edits. The search tests synonymous alternatives at up to 16 randomly selected codon positions per step and chooses the edit that most reduces the model's classification logit margin. It repeats this process until the prediction flips or the budget is exhausted.

\paragraph{Codon Position Sensitivity}

We wanted to know whether the models are more sensitive to changes at codon positions 1 and 2 than at position 3. Thus, we used integrated gradients (IG)~\citep{sundararajan2017axiomatic} to calculate the attribution at each nucleotide, and averaged the attributions across the first, second, and third positions of each codon. Since most synonymous codons have identical position 1 nucleotides, it would be reasonable to see codon position 1 receiving a larger attribution relative to the others. We also calculated flip rates for position 1, 2, and 3 modifications, respectively, for a more direct comparison.

\paragraph{Alternative gLMs}

We fine-tuned the Nucleotide Transformer v2-100m on the same CARD dataset and compared its robustness to DNABERT-2. DNABERT-2 has about 117 million parameters and uses variable-length BPE tokens, while NT v2-100m has about 100 million parameters and primarily uses six-nucleotide tokens. This comparison tests whether the observed sensitivity to nucleotide edits also occurs in a different pretrained model with a different tokenization.

\paragraph{Hyperparameter Selection and Randomness} 

Finally, we ran the contrastive fine-tuning and sequence generations on $\lambda \in \{0, \;0.5, \;1.0, \;2.0\}$ and $p \in \{0.2, \; 0.5, \;0.7\}$. We also ran $(\lambda, p) = (1.0, \;0.5)$ on seeds $7, 13, 42$ to test variability in our results.

\section{Experiment}
\label{sec:experiment}

\subsection{Data and Setup}

We use the \href{https://card.mcmaster.ca}{Comprehensive Antibiotic
Resistance Database (CARD)}~\citep{alcock2023card}, a collection of antibiotic-resistance genes,
their protein products, and associated phenotypes. We construct a binary
dataset using CARD resistance genes as positive examples and coding
sequences from four bacterial reference genomes as controls:
\textit{Escherichia coli} K-12, \textit{Salmonella enterica} serovar
Typhimurium LT2, \textit{Pseudomonas aeruginosa} PAO1, and
\textit{Bacillus subtilis} 168.

The dataset is divided into training, development, and test splits, as
shown in Table~\ref{tab:datasets}. The development split is used to select
hyperparameters and model checkpoints, while the test split is used for the
final evaluation. Each split is balanced between resistance genes and
controls, and the same frozen splits are used for all model comparisons.
Of the 1,888 test sequences, 1,863 are valid coding sequences and are
used for the variant-based robustness evaluation.

\paragraph{Training.}
We fine-tuned all DNABERT-2 models for 5 epochs with a learning rate of $3\times10^{-5}$, a batch size of 8, and a maximum input length of 512 tokens. The embedding $h_\theta$ is the attention-masked mean of the last hidden layer, and our contrastive temperature is $\tau=0.1$. Moreover, sequences that are not valid coding sequences still contribute to the classification loss, but are excluded from the contrastive loss. The contrastive models were trained with weight decay 0.01, and the baseline with 0. Notably, a matched control in the appendix (Table~\ref{tab:hyperparameters}) shows that this does not account for reported effects.

\paragraph{Evaluation protocol.}
For each valid test gene, we generated five variants of each type at each evaluation rate $p\in\{0.05, 0.1, 0.3\}$. Moreover, the synonymous, missense, and random variants of a gene edit the same number of nucleotides, which was 97.5 on average at $p = 0.3$, so differences between their flip rates cannot be attributed to edit size. Unless noted otherwise, all flip rates are reported at $p = 0.3$. Confidence intervals are 95\% intervals from 2,000 cluster-bootstrap resamples, where the test genes are grouped into 925 clusters by resistance ontology term or source genome so that closely related genes are not counted as independent. Finally, comparisons between two models are paired on the same genes and same variants.
\subsection{Baseline Classification and Robustness}

The fine-tuned DNABERT-2 baseline achieved 96.66\% accuracy and
96.66\% macro-F1 on the unedited test set. The SFR and
CFR were 7.58\% and 5.65\%, respectively, indicating sensitivity to
both synonymous edits and random substitutions. The MFR was 5.97\%, so
$\Delta_{MS}=-0.0161$ with a confidence interval of $[-0.0454,\,0.0276]$.
The interval includes zero, so we found no statistically clear
difference between the flip rates for matched missense and synonymous
variants (Table~\ref{tab:contrastive-arms}, first row).

The destructive variants point in a similar direction. Specifically, a single frameshift or nonsense edit destroyed the protein entirely, yet the baseline's DFR was only 0.23\%. These variants change just one nucleotide rather than about 98, so they are not size-matched to the others; this is why we use missense variants and $\Delta_{MS}$ for the main comparison.

\subsection{Contrastive Fine-Tuning and Missense Ablation}

Table~\ref{tab:contrastive-arms} compares the baseline with the three
contrastive training variants. At evaluation $p=0.3$, both Missense
Contrastive Fine-tuning variants reduced SFR and increased
$\Delta_{MS}$ relative to the baseline. For Random Positive, the paired
change in SFR was $-0.0395$ $[-0.0565,\,-0.0140]$ and the paired change
in $\Delta_{MS}$ was $+0.0718$ $[0.0408,\,0.1101]$, while macro-F1 changed
by less than 0.2 points. CFR did not change significantly, so after
training the model is more robust to a synonymous recoding than to a
random substitution of the same size (SFR 0.0363 as opposed to CFR 0.0614).
Targeted Positive notably did not show a clear robustness advantage over Random Positive and had a lower macro-F1.

Removing missense negatives reduced SFR further, but also correspondingly reduced
$\Delta_{MS}$ from 0.0557 to 0.0115. The paired difference in
$\Delta_{MS}$ between No-Missense and Random Positive was $-0.0442$
with a 95\% confidence interval of $[-0.0638,-0.0292]$, suggesting
that missense negatives may actually contribute to the model's different responses
to synonymous and missense edits. Without them, SFR, CFR, and MFR all fall together (see the No-Missense row of Table~\ref{tab:contrastive-arms}): in other words, the
model becomes less responsive to every kind of edit. Judged by SFR alone, then,
this ablated model would look like the best one, which is why we have chosen to report
$\Delta_{MS}$ alongside it.

\paragraph{Embedding geometry.}
We observe that the same change is visible in the representations. Specifically, for 300 test genes, we measured the distance from each gene's embedding to the embeddings of
its synonymous and missense copies. In the baseline, we found that the two distances are
about equal (ratio 0.95), and for 58.7\% of genes the missense copy is actually
the closer one. After contrastive fine-tuning, though, the missense copy is 2.34
times farther away than the synonymous copy, and it is the closer one for
just 4.0\% of genes.

\paragraph{Effect of edit rate.}
The improvement also seems to depend on how heavily the gene is recoded. At
$p=0.1$ the contrastive model's SFR did not differ significantly from the baseline SFR
(with a paired difference $-0.0008$ $[-0.0041,\,0.0031]$), and at $p=0.05$ it is
slightly higher ($+0.0034$ $[0.0004,\,0.0074]$). The gain, then, is largely
concentrated at edit rates close to the ones seen during training.

\subsection{Targeted Synonymous Attacks}

The targeted search flipped the baseline prediction for 20.50\% of
test genes within 12 synonymous edits, compared with just 0.75\% under
the same number of random synonymous edits (Table~\ref{tab:targeted-attacks}). Moreover, contrastive fine-tuning did not produce a statistically clear improvement against this search, demonstrating that greater consistency under random edits did not necessarily translate
to robustness against more targeted edits. The flip-within-budget rate was
19.00\% for Random Positive (with a paired difference $-0.0150$
$[-0.0495,\,0.0105]$) and 21.79\% for Targeted Positive ($+0.0129$
$[-0.0453,\,0.0467]$). Across three training seeds, we found that even the sign of the
change is not consistent (Table~\ref{tab:seed-replicates}). However, we note that the
search examines only 16 of $\sim$290 recodable codons at
each step, so these rates are best interpreted as a lower bound on how many genes can be
flipped.

\begin{figure}[H]
  \centering
  \includegraphics[width=\linewidth]{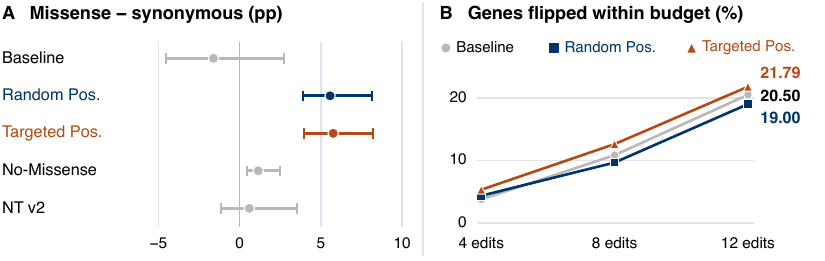}
  \caption{\textbf{Plot A} shows the missense flip rate minus the synonymous flip rate at $p=0.3$, in percentage points (pp). Bars show 95\% cluster-bootstrap confidence intervals. We find that both missense contrastive models have positive gaps, while the intervals for the two baselines include zero.
  \textbf{Plot B} shows the percentage of the 1,863 test genes whose prediction changed within the indicated edit budget. With 12 edits, all three DNABERT-2 models fall between 19.00\% and 21.79\%. Both panels use training seed 42 (Tables~\ref{tab:contrastive-arms} and~\ref{tab:targeted-attacks}).}
  \label{fig:model-comparison}
\end{figure}

\subsection{Transfer of Targeted Edits}

The targeted search necessarily queries the model it attacks, so we explored whether
the recodings it finds are specific to that model. For each gene the
search flipped, then, we kept the recoded sequence and also scored it on the other
two models alongside a control built from the same gene with the same
number of synonymous edits at random positions (7.7 edits on average).
Note that a recoding transfers if it changes the target model's prediction for
that gene.

We found that transfer exceeded the random control in all four cases, but it was often small
(Table~\ref{tab:transfer}). Recodings found on the baseline flipped the
Random Positive model for 7.40\% of genes and NT v2 for 6.12\%, against
2.55\% and 2.04\% for random edits; recodings found on the Random
Positive model flipped the baseline for 12.29\%. Therefore, between 88\% and 94\%
of the recodings that flipped one model therefore left another model's
prediction unchanged. It seems that most of what the search exploits is specific to
the model it queries, but there is a smaller component that carries over even to
a different architecture and tokenizer. The two directions also differ in
point estimate, but we did not test that difference.

Notably, this analysis uses one training seed and only the genes the search
flipped. Rerunning the search for it flipped 21.04\% and 19.22\% of
genes, against 20.50\% and 19.00\% in Table~\ref{tab:targeted-attacks},
and about 2\% of the saved recodings no longer flipped their own source
model when scored again in a different batch. We largely attribute both to genes
which possess a prediction margin that is close to zero.

\begin{figure}[H]
  \centering
  \includegraphics[width=\linewidth]{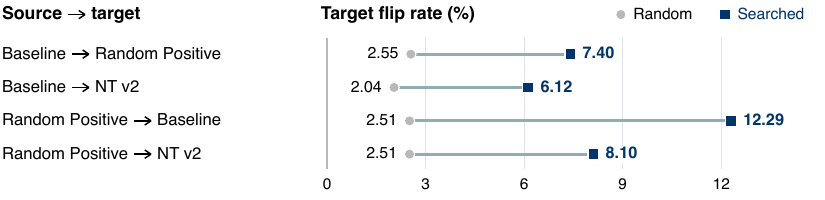}
  \caption{\textbf{Transferability of adversarial synonymous edits
  across models.} For genes whose prediction changed on the source model (392 for Baseline, 358 for Random Positive), squares show how often the same edits changed the target prediction, while circles show the rate for equally many random synonymous edits per gene. Transfer exceeded the control in all four comparisons (Table~\ref{tab:transfer}).}
  \label{fig:transfer}
\end{figure}

\subsection{Codon Position and a Second Model}

For both the baseline and contrastively fine-tuned DNABERT-2,
synonymous edits at codon position 1 caused approximately three times
as many flips as edits at position 3. Integrated gradients gave similar
attribution scores across positions, but could not reliably resolve
individual codon positions because the tokenizer groups nucleotides
into tokens that often cross codon boundaries (Table~\ref{tab:codon-position} in the appendix).

The Nucleotide Transformer v2 baseline had an SFR of 7.72\% at
$p=0.3$, close to DNABERT-2's 7.58\% (Table~\ref{tab:contrastive-arms},
last row). For both models, the confidence
interval for $\Delta_{MS}$ included zero, showing no statistically clear
difference between their flip rates for matched missense and synonymous
variants.

\begin{figure}[H]
  \centering
  \includegraphics[width=\linewidth]{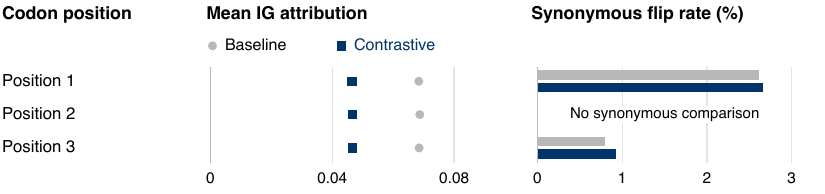}
  \caption{\textbf{Codon position and integrated gradients.} Mean integrated gradients (IG) varied little across positions within each model (left). With 20 synonymous nucleotide edits per gene, predictions changed about three times as often at position 1 as at position 3 (right). Position 2 had no synonymous comparison (Table~\ref{tab:codon-position}).}
  \label{fig:codon-position}
\end{figure}

\subsection{Hyperparameters and Random Seeds}

Across three training seeds, contrastive fine-tuning with
$\lambda=1.0$ and training $p=0.5$ reduced SFR and increased
$\Delta_{MS}$ relative to the corresponding baselines
(Table~\ref{tab:seed-replicates} in the appendix). The baseline's own
SFR varied from 7.58\% to 12.51\% across seeds, so seed 42, which we use
for the main tables, seems to be the least fragile of the three baselines.

In the single-seed hyperparameter analysis (Table~\ref{tab:hyperparameters} in the appendix), $\lambda=1.0$ gave the largest $\Delta_{MS}$ among the tested values at $p=0.5$, while training with $p=0.2$ gave a larger $\Delta_{MS}$ than $p=0.5$ at $\lambda=1.0$, although it also increased CFR. The main contrastive experiments used $\lambda=1.0$ and $p=0.5$, selected with the development split; $p=0.2$ was later found to be more robust but would require future testing on more seeds before confirming its robustness.

\begin{figure}[H]
  \centering
  \includegraphics[width=\linewidth]{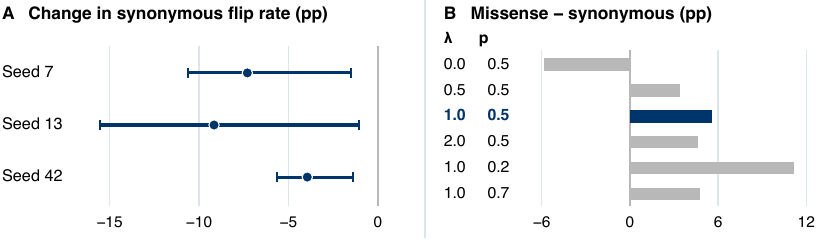}
  \caption{\textbf{Plot A} shows the synonymous flip rate for Random Positive minus the baseline rate for the same training seed. All three differences are negative, and the paired 95\% cluster-bootstrap intervals exclude zero.
  \textbf{Plot B} shows the missense minus synonymous flip rate for one contrastive loss weight $\lambda$ and training recoding rate $p$ at seed 42. Navy marks the setting selected by development loss ($\lambda=1.0$, $p=0.5$). Both panels report percentage points (pp) at evaluation $p=0.3$ (Tables~\ref{tab:seed-replicates} and~\ref{tab:hyperparameters}).}
  \label{fig:seeds-and-settings}
\end{figure}

\section{Conclusion}
\label{sec:conclusion}

We demonstrate that a DNABERT-2 classifier that reaches 97\% accuracy on resistance-gene
classification changes its prediction for 7.6\% of synonymous variants.
For both DNABERT-2 and Nucleotide Transformer v2, we found no statistically clear
difference in flip rates between synonymous and missense edits of the same size.
Therefore, accuracy on the original test set says little
about whether a genome language model has learned which edits matter.
Contrastive fine-tuning with synonymous positives and matched missense
negatives approximately halved the synonymous flip rate at no meaningful cost
in macro-F1, and it also made the model respond more to missense edits than to
synonymous ones across all three training seeds that we examined. The ablation shows that
missense negatives substantially increased this gap, although a smaller positive gap
remained without them.

The improvement under random synonymous edits did not clearly extend to targeted edits.
A targeted search still flips about one in five genes within 12
synonymous edits, before and after training. Moreover, training on random or
embedding-ranked positives did not significantly reduce the targeted flip rate
in our experiments, which matches the broader
takeaway that robustness to random perturbations does not imply robustness
to adversarial ones. The recodings such a search finds are largely
specific to the model it queried: they flip a second model for 6\% to
12\% of genes, above the 2\% to 3\% of random recodings but far from
complete transfer. Training directly on targeted recodings, in the style
of adversarial training, then, represents a natural and promising next step.

We also note several limitations of our study. First, we study only one binary task on one
dataset, and related alleles of the same gene can appear in both the
training and test splits, so it is plausible that the reported accuracy overstates
generalization to new gene families. Moreover, a flip is measured against the
model's own original prediction; we have no experimental labels for
edited sequences, and synonymous changes can affect expression in a
living cell even though the protein is unchanged. The robustness gain is largely
concentrated at high edit rates and is slightly negative at $p=0.05$.
Next, the targeted search is also incomplete, so it only really provides a lower bound on
vulnerability. Finally, the ablation, hyperparameter, and transfer
analyses use a single seed, and hyperparameters were selected by
development loss, which does not measure $\Delta_{MS}$ directly.

\section*{Author Contributions}

Cheng-You Ho built the CARD data pipeline and frozen splits, trained the baseline and contrastive models, ran the robustness, targeted-search, seed, ablation, hyperparameter, and codon-position experiments on the cluster, and wrote Sections~\ref{sec:problem}--\ref{sec:approach} and the first draft of Section~\ref{sec:experiment}. Hriday Meka wrote the codon-level variant generators and their tests, drafted the experimental approach and evaluation-metric sections of the proposal used here, designed and ran the attack-transfer experiment (Table~\ref{tab:transfer}), re-ran experiments and checked reported numbers against saved result files, reviewed previous sections, revised and extended Section~\ref{sec:experiment}, and wrote Section~\ref{sec:conclusion}. Both authors used AI assistants for assistance in writing scripts and to draft and edit text; both have reviewed the results and are responsible for the content.

\section*{Reproducibility}

The code and summary data are available at\\
\url{https://github.com/Cyh1368/contrastive-genome-robustness}.\\
Running \texttt{./reproduce.sh} sets up the environment, verifies the input files,
and regenerates Tables~\ref{tab:datasets}, \ref{tab:contrastive-arms},
\ref{tab:targeted-attacks}, and~\ref{tab:seed-replicates} from saved counts and scores.
It also redraws a UMAP plot from saved coordinates. The repository covers the
statistical analysis. 

\setlength{\bibsep}{3pt}
\bibliographystyle{plainnat}
\newpage
\bibliography{references}

\clearpage
\appendix
\section{Appendix}
\label{sec:appendix}
\paragraph{Note on a corrected control.}
We note that an earlier version of the missense generator had the capability to introduce premature
stop codons and changed about twice as many nucleotides as the matched synonymous variant. We have made sure that all results in this report use the corrected generator, which introduces no stop codons and matches the synonymous edit positions exactly, and all contrastive models were retrained with it.

\setlength{\tabcolsep}{4pt}
\setlength{\intextsep}{5pt}
\captionsetup[table]{font=small,skip=3pt}
\renewcommand{\arraystretch}{0.97}

\begin{table}[H]
  \centering
  \caption{\textbf{CARD-derived binary dataset.}
  Each split is balanced between resistance genes and controls.
  Valid coding sequences contain only A/C/G/T, are in frame, have a start
  and a terminal stop codon, and have no internal stop codons.}
  \label{tab:datasets}
  \begin{tabular}{lrrr}
    \toprule
    Split & Resistance genes & Controls & Total \\
    \midrule
    Train & 4,401 & 4,401 & 8,802 \\
    Development & 943 & 943 & 1,886 \\
    Test & 944 & 944 & 1,888 \\
    \midrule
    Total & 6,288 & 6,288 & 12,576 \\
    \bottomrule
  \end{tabular}
\end{table}

\begin{table}[H]
  \centering
  \small
  \caption{\textbf{Comparison of models at evaluation $p=0.3$.}
  Results use training seed 42. All metrics are
  calculated on the 1,863 valid coding sequences in the test set.
  Flip rates and $\Delta_{MS}$ are fractions; brackets show 95\%
  cluster-bootstrap confidence intervals for $\Delta_{MS}$.
  $^*$ indicates that the interval excludes zero. The last row is the
  Nucleotide Transformer v2 baseline \textit{without} contrastive loss.}
  \label{tab:contrastive-arms}
  \begin{tabular}{lrrrrr}
    \toprule
    Model & Macro-F1$\,\uparrow$ & SFR$\,\downarrow$ & CFR & MFR & $\Delta_{MS}\uparrow$ [95\% CI] \\
    \midrule
    Baseline
      & 0.9667 & 0.0758 & 0.0565 & 0.0597
      & $-0.0161\;[-0.0454,\,0.0276]$ \\
    Missense, Random Positive
      & 0.9651 & 0.0363 & 0.0614 & 0.0920
      & $+0.0557\;[0.0389,\,0.0817]^*$ \\
    Missense, Targeted Positive
      & 0.9608 & 0.0435 & 0.0707 & 0.1011
      & $+0.0576\;[0.0396,\,0.0822]^*$ \\
    No-Missense
      & 0.9699 & 0.0304 & 0.0353 & 0.0419
      & $+0.0115\;[0.0046,\,0.0249]^*$ \\
    \midrule
    NT v2 (baseline)
      & 0.9506 & 0.0772 & 0.0793 & 0.0832
      & $+0.0060\;[-0.0113,\,0.0356]$ \\
    \bottomrule
  \end{tabular}
\end{table}

\begin{table}[H]
  \centering
  \small
  \caption{\textbf{Robustness against targeted synonymous edits.}
  Fraction of the 1,863 valid test genes whose prediction is flipped by
  12 random synonymous edits, and by the targeted search within 4, 8, and
  12 edits (training seed 42).}
  \label{tab:targeted-attacks}
  \begin{tabular}{lccccc}
    \toprule
    & Random & \multicolumn{3}{c}{Targeted search} & \\
    \cmidrule(lr){3-5}
    Model & 12 edits$\,\downarrow$ & 4 edits$\,\downarrow$ & 8 edits$\,\downarrow$ & 12 edits$\,\downarrow$
          & Change at 12 edits$\,\downarrow$ [95\% CI] \\
    \midrule
    Baseline & 0.0075 & 0.0376 & 0.1084 & 0.2050 & --- \\
    Missense, Random Positive & 0.0091 & 0.0435 & 0.0966 & 0.1900
      & $-0.0150\;[-0.0495,\,0.0105]$ \\
    Missense, Targeted Positive & 0.0086 & 0.0531 & 0.1261 & 0.2179
      & $+0.0129\;[-0.0453,\,0.0467]$ \\
    \bottomrule
  \end{tabular}
\end{table}

\clearpage
\begin{table}[H]
  \centering
  \small
  \caption{\textbf{Transfer of targeted synonymous edits between models.}
  For each gene flipped on the source model, the recoding found by the
  search and a control with the same number of random synonymous edits
  are scored on the target model. Entries are the fraction whose target
  prediction differs from the target's prediction on the unedited gene.
  $^*$ indicates that the interval excludes zero.}
  \label{tab:transfer}
  \begin{tabular}{llcccc}
    \toprule
    Source & Target & Genes & Searched$\,\downarrow$ & Random$\,\downarrow$
           & Difference$\,\downarrow$ [95\% CI] \\
    \midrule
    Baseline & Random Positive & 392 & 0.0740 & 0.0255
      & $+0.0485\;[0.0136,\,0.0751]^*$ \\
    Baseline & NT v2 & 392 & 0.0612 & 0.0204
      & $+0.0408\;[0.0091,\,0.0615]^*$ \\
    Random Positive & Baseline & 358 & 0.1229 & 0.0251
      & $+0.0978\;[0.0654,\,0.1538]^*$ \\
    Random Positive & NT v2 & 358 & 0.0810 & 0.0251
      & $+0.0559\;[0.0151,\,0.0827]^*$ \\
    \bottomrule
  \end{tabular}
\end{table}

\begin{table}[H]
  \centering
  \small
  \caption{\textbf{Effect of contrastive fine-tuning across three
  training seeds.} Differences are relative to the baseline trained
  with the same seed. Flip rates are evaluated at $p=0.3$; intervals
  are paired 95\% cluster-bootstrap confidence intervals.}
  \label{tab:seed-replicates}
  \begin{tabular}{lccc}
    \toprule
    Seed & Change in SFR$\,\downarrow$ & Change in $\Delta_{MS}\uparrow$
         & Change in flip-within-budget$\,\downarrow$ \\
    \midrule
    7  & $-0.0730\;[-0.1064,-0.0152]$
       & $+0.0897\;[+0.0349,+0.1558]$
       & $-0.0011\;[-0.0440,+0.0475]$ \\
    13 & $-0.0916\;[-0.1553,-0.0106]$
       & $+0.1276\;[+0.0703,+0.2013]$
       & $+0.0075\;[-0.0095,+0.0284]$ \\
    42 & $-0.0395\;[-0.0565,-0.0140]$
       & $+0.0718\;[+0.0408,+0.1101]$
       & $-0.0150\;[-0.0495,+0.0105]$ \\
    \bottomrule
  \end{tabular}
\end{table}

\begin{table}[H]
  \centering
  \small
  \caption{\textbf{Effect of contrastive weight $\lambda$ and training
  recoding rate $p$.} All models use training seed 42; flip rates are
  evaluated at $p=0.3$. The selected configuration is shown in bold.
  The $\lambda=0$ row is trained with the contrastive training script
  with the contrastive term switched off. It differs from the baseline in
  Table~\ref{tab:contrastive-arms} because that script uses weight decay
  0.01 while the baseline script uses 0; with weight decay set to 0 in
  both, $\Delta_{MS}$ is $-0.0251$ without the contrastive term and
  $+0.0502$ with it ($\lambda=1.0$, $p=0.5$), so the difference in weight
  decay does not account for the effect of contrastive fine-tuning.}
  \label{tab:hyperparameters}
  \begin{tabular}{ccrrr}
    \toprule
    $\lambda$ & Training $p$ & SFR$\,\downarrow$ & CFR & $\Delta_{MS}\uparrow$ \\
    \midrule
    0.0 & 0.5 & 0.1110 & 0.0625 & $-0.0586$ \\
    0.5 & 0.5 & 0.0373 & 0.0485 & $+0.0340$ \\
    \textbf{1.0} & \textbf{0.5} & \textbf{0.0363}
      & \textbf{0.0614} & $\mathbf{+0.0557}$ \\
    2.0 & 0.5 & 0.0388 & 0.0599 & $+0.0465$ \\
    1.0 & 0.2 & 0.0349 & 0.0718 & $+0.1114$ \\
    1.0 & 0.7 & 0.0465 & 0.0729 & $+0.0479$ \\
    \bottomrule
  \end{tabular}
\end{table}

\begin{table}[H]
  \centering
  \small
  \caption{\textbf{Codon position sensitivity.}
  IG values are mean attribution magnitudes. Flip rates use variants
  with 20 nucleotide edits, all at the specified codon position and
  with the specified protein consequence. Brackets show paired 95\%
  gene-clustered bootstrap confidence intervals; $^*$ indicates an
  interval excluding zero. IG values have limited positional resolution
  because tokens often cross codon boundaries.}
  \label{tab:codon-position}
  \begin{tabular}{lcc}
    \toprule
    Measurement & Baseline & Contrastive \\
    \midrule
    \multicolumn{3}{l}{\textit{Mean IG attribution}} \\
    Position 1 & 0.0684 & 0.0465 \\
    Position 2 & 0.0687 & 0.0466 \\
    Position 3 & 0.0685 & 0.0466 \\
    \midrule
    \multicolumn{3}{l}{\textit{Flip rate}} \\
    Position 1, synonymous & 0.0262 & 0.0266 \\
    Position 1, missense   & 0.0093 & 0.0111 \\
    Position 2, missense   & 0.0095 & 0.0117 \\
    Position 3, synonymous & 0.0080 & 0.0093 \\
    Position 3, missense   & 0.0102 & 0.0119 \\
    \midrule
    \multicolumn{3}{l}{\textit{Paired flip-rate difference [95\% CI]}} \\
    Pos. 1 syn. $-$ pos. 3 syn.
      & $0.0182\;[0.0117,\,0.0256]^*$
      & $0.0173\;[0.0108,\,0.0244]^*$ \\
    Pos. 1 syn. $-$ pos. 1 miss.
      & $0.0169\;[0.0095,\,0.0245]^*$
      & $0.0154\;[0.0082,\,0.0230]^*$ \\
    Pos. 3 syn. $-$ pos. 3 miss.
      & $-0.0022\;[-0.0059,\,0.0013]$
      & $-0.0026\;[-0.0063,\,0.0007]$ \\
    Pos. 1 miss. $-$ pos. 2 miss.
      & $-0.0002\;[-0.0037,\,0.0034]$
      & $-0.0006\;[-0.0037,\,0.0026]$ \\
    Pos. 1 miss. $-$ pos. 3 miss.
      & $-0.0009\;[-0.0043,\,0.0022]$
      & $-0.0007\;[-0.0043,\,0.0028]$ \\
    \bottomrule
  \end{tabular}
\end{table}

\end{document}